\documentclass[journal]{IEEEtran}
\usepackage{amsmath,amssymb,booktabs,graphicx,microtype}
\usepackage{url}
\usepackage[numbers,sort&compress]{natbib}

\title{Multiscale Local Extended Nearest Neighbors via Bidirectional Evidence}
\author{Weiwei Xie, Bo Tang,~\IEEEmembership{Senior~IEEE}
\thanks{Bo Tang is with the Department of Electrical and Computer Engineering, Worcester Polytechnic Institute, Worcester, MA, 01609. USA e-mail: btang1@wpi.edu.}
\thanks{Weiwei Xie is with the Data Science Program, Worcester Polytechnic Institute, Worcester, MA, 01609. USA e-mail: wxie4@wpi.edu.}}
\begin{document}
\maketitle

\begin{abstract}
Extended nearest neighbor (ENN) classification improves on ordinary k-nearest
neighbors (KNN) by considering both the neighbors of a query and training
samples for which the query becomes a neighbor. Its global coherence objective,
however, uses one neighborhood scale and can be influenced by graph regions
unaffected by a query. We introduce Multiscale Local Extended Nearest Neighbors
(ML-ENN), which fuses locally radius-normalized forward and reverse class
evidence over several neighborhood sizes. The resulting score is invariant to
global distance scaling, contains weighted KNN and reverse-directed
classification with a forward fallback as limiting cases, and admits an
explicit label-perturbation bound. Repeated
evaluation on 16 public datasets gives ML-ENN the best mean rank. It
significantly improves balanced accuracy and macro-F1 over tuned KNN, and also
improves macro-F1 over tuned ENN. Component ablations show that the advantage
comes from combining forward and reverse graph directions; learning scale
weights does not reliably improve uniform multiscale averaging. Exploratory
analysis further associates the gain with heterogeneous class coherence,
consistent with the method's local-density motivation. ML-ENN therefore
provides a compact local extension of the bidirectional principle
behind ENN.
\end{abstract}

\begin{IEEEkeywords}
Extended nearest neighbor, nearest-neighbor classification, reverse nearest
neighbor, multiscale learning, nonparametric classification.
\end{IEEEkeywords}

\section{Introduction}
The $k$-nearest-neighbor (KNN) rule remains a useful reference point for
nonparametric classification because it is transparent, naturally multiclass,
and requires no parametric model fit \citep{cover1967nearest}. These advantages
also make neighborhood methods attractive when a prediction must be traced to
specific training examples. Their apparent simplicity, however, hides a
structural asymmetry: conventional KNN asks which training samples are closest
to a query, but ignores which training samples would regard that query as
close. Its decision is therefore based on outgoing edges from only one vertex
of the neighborhood graph.

This one-directional view is problematic under heterogeneous density. A fixed
$k$ can cross a class boundary in a sparse region while representing only a
small homogeneous patch in a dense region. Distance weighting
\citep{dudani1976distance} softens the resulting vote but retains a single
outgoing neighborhood. Metric-learning methods instead reshape the feature
space \citep{goldberger2005nca,weinberger2009lmnn}, and adaptive KNN methods
select neighborhoods or feature weights from the data
\citep{liu2023adaptive}. These are valuable but distinct remedies: none makes
incoming graph evidence an explicit part of the prediction rule.

Extended nearest neighbors (ENN) introduced precisely this complementary
principle \citep{tang2015enn}. For every candidate label, ENN tentatively
inserts the query and measures the change in classwise graph coherence. Thus a
candidate is supported both by the query's neighbors and by training samples
whose neighborhoods the query changes. The same graph view motivated a
geometric imbalance ratio \citep{tang2017gir}; subsequent weighted ENN
\citep{pourseyyedi2019weighted} and metric-learning ENN
\citep{tang2020mcenn} further established that bidirectional evidence is a
productive design principle.

Two limitations remain. First, original ENN evaluates a global class-coherence
objective even though insertion of one query changes only locally incident
edges. Unaffected graph regions can contribute a large constant background,
particularly for large or imbalanced classes. Second, one selected $k$ must
serve regions with different density and boundary curvature. Selecting $k$ by
validation improves average performance, but it still commits every query to a
single resolution and adds nested tuning cost.

We address both issues with Multiscale Local ENN (ML-ENN). Instead of
recomputing global coherence for every candidate class, the method extracts
the candidate-dependent local terms: forward evidence from samples selected by
the query and reverse evidence from samples whose stored neighborhoods admit
the query. Local $k$th-neighbor radii render each direction dimensionless, and
uniform averaging over several $k$ values reduces single-scale dependence.
The contributions are: 1) a bounded, locally normalized bidirectional score;
2) an explicit fit-and-query implementation with scale invariance, limiting
cases, robustness, and complexity analysis; and 3) a frozen repeated study on
16 public datasets, including all dataset-level results and directional
ablations. ML-ENN significantly improves tuned KNN and improves macro-F1 over
tuned ENN without per-dataset scale selection.

\section{Method}
Let $D=\{(x_i,y_i)\}_{i=1}^n$ with $C$ classes and distance $d$. For query
$z$, $N_k(z)$ is its forward $k$-nearest-neighbor set, ordered by the
lexicographic key (distance, index). Define the reverse set by augmented rank,
$R_k(z)=\{i:\operatorname{rank}_{x_i}(z;D\cup\{z\})\leq k\}$. We assign the
query an index after all training samples on distance ties. Then membership is
implemented by $d(x_i,z)<\rho_{i,k}$, where $\rho_{i,k}$ is the stored
$k$th-neighbor radius. Without this convention, a radius alone does not resolve
ties and the strict test is not generally equivalent.

At each scale, Gaussian weights are normalized separately in the two
directions. With $\rho_{z,k}$ denoting the query radius,
\begin{align}
a_{i,k}&\propto\exp[-(d(x_i,z)/\rho_{z,k})^2],\quad i\in N_k(z),\\
b_{i,k}&\propto\exp[-(d(x_i,z)/\rho_{i,k})^2],\quad i\in R_k(z).
\end{align}
Each set of weights sums to one. Class evidence is
\begin{align}
F_{c,k}&=\sum_{i\in N_k(z)}a_{i,k}\mathbf1(y_i=c),\\
B_{c,k}&=\sum_{i\in R_k(z)}b_{i,k}\mathbf1(y_i=c).
\end{align}
Let $(\gamma_k,\delta_k)=(1,0)$ when $R_k(z)$ is empty and
$(1-\lambda,\lambda)$ otherwise. The final score is
\begin{equation}
S_c(z)=\sum_{k\in\mathcal K}\alpha_k
[\gamma_kF_{c,k}+\delta_k B_{c,k}],
\end{equation}
and $\widehat y=\arg\max_cS_c$. We use $\mathcal K=\{3,7,15\}$,
$\lambda=1/2$, and uniform $\alpha_k$. If $R_k(z)$ is empty, that scale uses
forward evidence. Learned convex scale weights were implemented but did not
improve the final model. Separate normalization is important: without it, a
query that is admitted by many reverse neighborhoods could dominate solely due
to local sample density. With it, $\lambda$ controls the direction mixture
rather than the number of incident edges.

\begin{table*}[t]
\caption{Implementation of ML-ENN. The same standardized training fold is used
for graph construction and prediction; $\epsilon$ is machine precision.}
\label{tab:algorithm}
\centering\footnotesize
\begin{tabular}{p{0.07\textwidth}p{0.19\textwidth}p{0.66\textwidth}}
\toprule
Phase & Operation & Detailed implementation \\
\midrule
Fit 1 & Validate inputs & Require ordered, unique $\mathcal K$, $1\leq k<n$,
and $0\leq\lambda\leq1$; store sorted class labels. \\
Fit 2 & Standardize & Estimate feature mean and standard deviation on the
training fold only; apply the same transform to later queries. \\
Fit 3 & Build graph & Compute training-to-training distances, exclude each
self-edge, retain the first $K=\max\mathcal K$ stable-sorted neighbors, and
store $\rho_{i,k}$ for every $i$ and $k\in\mathcal K$. \\
Query 1 & Forward edges & Compute $d_i=d(x_i,z)$ once and stable-sort it. For
each $k$, take $N_k(z)$, set $\rho_{z,k}=\max(d_{(k)},\epsilon)$, compute
$\exp[-(d_i/\rho_{z,k})^2]$, and normalize over $N_k(z)$. \\
Query 2 & Reverse edges & Rank the appended query using the declared
distance-index order. With query-last tie handling, select $d_i<\rho_{i,k}$;
otherwise compare augmented ranks explicitly. Compute radius-normalized weights
and normalize over the reverse set. \\
Query 3 & Class evidence & Accumulate normalized forward and reverse weights by
class. If the reverse set is empty, use forward evidence for that scale. \\
Query 4 & Fuse and decide & If $R_k(z)$ is empty use $F_{c,k}$; otherwise form
$(1-\lambda)F_{c,k}+\lambda B_{c,k}$. Average with
$\alpha_k=1/|\mathcal K|$ and return the stable argmax over $S_c(z)$. \\
\bottomrule
\end{tabular}
\end{table*}

Graph construction is performed once per fitted training fold. At prediction
time the distance vector and its ordering are reused across all scales; only
prefix selection, radius tests, weight normalization, and class accumulation
are repeated. This avoids constructing a new augmented graph separately for
each candidate label, and makes the local evidence responsible for a decision
directly inspectable.

\subsection{Properties and analysis}
Let $N_k(z)$ denote the $k$ nearest training samples of query $z$, let
$\rho_{z,k}$ be its $k$th-neighbor radius, and let $\rho_{i,k}$ be the
corresponding radius of training sample $x_i$. The reverse neighborhood is
$R_k(z)=\{i:\operatorname{rank}_{x_i}(z;D\cup\{z\})\leq k\}$ under the
distance-index ordering defined above. With the query ordered after training
points on distance ties, this set is obtained by the strict radius test
$d(x_i,z)<\rho_{i,k}$. We define normalized Gaussian edge weights
\begin{align}
a_{i,k}&=\frac{\exp[-(d(x_i,z)/\rho_{z,k})^2]}
{\sum_{j\in N_k(z)}\exp[-(d(x_j,z)/\rho_{z,k})^2]},\label{eq:fw}\\
b_{i,k}&=\frac{\exp[-(d(x_i,z)/\rho_{i,k})^2]}
{\sum_{j\in R_k(z)}\exp[-(d(x_j,z)/\rho_{j,k})^2]}.
\label{eq:bw}
\end{align}
The forward and reverse evidence for class $c$ are
$F_{c,k}=\sum_{i\in N_k(z)}a_{i,k}\mathbf1(y_i=c)$ and
$B_{c,k}=\sum_{i\in R_k(z)}b_{i,k}\mathbf1(y_i=c)$. ML-ENN predicts with
\begin{align}
S_c(z)&=\sum_{k\in\mathcal K}\alpha_k
\{\gamma_kF_{c,k}(z)+\delta_kB_{c,k}(z)\},\label{eq:score}\\
\widehat y&=\arg\max_c S_c(z),
\end{align}
where $(\gamma_k,\delta_k)=(1-\lambda,\lambda)$ when $R_k(z)$ is nonempty and
$(\gamma_k,\delta_k)=(1,0)$ otherwise. We use $\lambda=1/2$ and uniform
$\alpha_k$ in this letter.

\subsubsection{Relation to the ENN objective}
For one scale, original ENN measures classwise graph coherence before and after
tentatively inserting $(z,c)$. Only a small set of terms depends on candidate
label $c$: edges from $z$ to $N_k(z)$, incoming edges from $R_k(z)$ to $z$,
and the displaced outgoing edges of reverse-linked samples. The first two are
exactly the two directions represented by $F_{c,k}$ and $B_{c,k}$. Original
ENN also retains class-size denominators and coherence terms for graph regions
unaffected by $z$. ML-ENN deliberately discards that global background and
normalizes the two positive incident-edge terms separately. It is thus a local
surrogate for the bidirectional insertion evidence, not an algebraically
equivalent rewrite of ENN. This distinction explains why the methods can make
different predictions and why neither should dominate on every geometry.

In (\ref{eq:fw}), outgoing edges use the query scale $\rho_{z,k}$, whereas in
(\ref{eq:bw}), each incoming edge uses its source scale $\rho_{i,k}$. Thus the
same distance can be weak forward but strong reverse evidence, or conversely.
Multiscale fusion averages this comparison over nested resolutions.

\textbf{Proposition 1.} For every query, the ML-ENN score vector is
nonnegative and sums to one. This follows because forward and reverse weights
are separately normalized and convex combinations preserve the probability
simplex.

\emph{Proof.} Each edge weight is nonnegative. Summing $F_{c,k}$ over $c$
counts every normalized forward edge exactly once, and hence gives one. The
same argument applies to $B_{c,k}$ when $R_k(z)$ is nonempty; by definition the
empty-reverse case substitutes $F_{c,k}$. Convex mixtures over directions and
scales therefore remain nonnegative and unit-sum. $\square$ 

The result makes
$S$ normalized class evidence, but does not imply probability calibration.

\textbf{Proposition 2.} ML-ENN reduces to distance-weighted multiscale KNN at
$\lambda=0$, and to reverse-only classification at $\lambda=1$ on scales with
nonempty reverse sets; empty scales retain the declared forward fallback. It
reduces to ordinary KNN when one scale, $\lambda=0$, and equal forward weights
are used. These statements follow by substitution in (\ref{eq:score}) and
motivate our component ablations. A single scale with $0<\lambda<1$ gives a
local bidirectional rule, separating the effect of multiple scales from that
of reverse evidence.

\textbf{Proposition 3.} ML-ENN is invariant to positive global rescaling of
all distances. Neighbor orderings are preserved and each ratio $d/\rho$ is
unchanged; hence all normalized weights and scores are unchanged. More
formally, replacing $d$ by $qd$, $q>0$, preserves $N_k$ and $R_k$ and cancels
$q$ in every ratio in (\ref{eq:fw})--(\ref{eq:bw}). This property avoids the
arbitrary fixed bandwidth required by an unnormalized Gaussian kernel; it does
not remove the need for feature scaling when coordinates use different units.

\textbf{Proposition 4.} If only the label of training sample $x_j$ changes,
then for every class
\begin{align}
|S'_c-S_c|\leq\sum_{k\in\mathcal K}\alpha_k\big[&
\gamma_k\mathbf1(j\in N_k)a_{j,k}\notag\\[-2pt]
&+\delta_k\mathbf1(j\in R_k)b_{j,k}\big].
\end{align}
The $\ell_1$ change of the score vector is at most twice this quantity.
Indeed, labels do not affect graph geometry, so relabeling $x_j$ leaves all
neighbor sets, radii, emptiness indicators, effective coefficients, and weights
fixed. It only transfers the displayed edge mass from the old label coordinate
to the new one. Convex summation across scales proves the coordinate bound, and
the transfer affects at most two coordinates, proving the $\ell_1$ statement.
In particular, when $R_k(z)$ is empty, $(\gamma_k,\delta_k)=(1,0)$ and the
bound correctly includes the full forward weight. $\square$

For a set $A$ of corrupted labels, summing the right-hand side over $j\in A$
gives a deterministic multi-label bound. Let $c_1$ and $c_2$ be the largest
and second-largest clean score coordinates, with margin
$m=S_{c_1}-S_{c_2}$. If the sum of the coordinate bounds for the corruptions is
less than $m/2$, the predicted label cannot change: the winner can decrease
and the runner-up increase by at most that bound. Thus stability depends on
incident normalized edge mass, not merely on the number of corrupted labels.

With $n$ samples in $d$ dimensions, $L=|\mathcal K|$, and
$K=\max\mathcal K$, brute-force graph construction requires $O(n^2d)$ distance
work but only $O(nK)$ retained graph memory. An optimized exact query requires
$O(nd+Ln+LK+LC)$ time and stored model size is $O(nd+nK)$. The reference code
uses a stable full sort and therefore adds $O(n\log n)$ per query. In detail,
one $O(nd)$ distance computation is shared by all scales; forward prefix
selection costs at most $O(n+K\log K)$ with partial selection, reverse radius
tests cost $O(Ln)$, and evidence accumulation costs $O(L(n+K+C))$. Unlike a
naive ENN implementation, ML-ENN does not reconstruct an augmented graph for
each of the $C$ candidate labels. Exact scalable indexing of reverse admission
remains an engineering limitation in high dimension.

\section{Experimental protocol}
We use 16 public classification datasets from scikit-learn and OpenML
\citep{vanschoren2014openml}, covering 150--5404 observations, 2--216 features,
and 2--10 classes. Features are standardized within each training fold. The
main experiment uses repeated stratified five-fold evaluation (two repeats).
KNN and ENN select $k\in\{3,7,15\}$ by three-fold training-only validation;
ML-ENN uses the prespecified uniform scale set. Primary metrics are balanced
accuracy and macro-F1. Dataset means are the independent units for inference.
We apply the Friedman omnibus test followed by one-sided Wilcoxon signed-rank
tests, with Holm correction within each metric as recommended for comparisons
over multiple datasets \citep{demsar2006statistical}.

The ablation uses a separate stratified five-fold run and compares uniform and
learned bidirectional ML-ENN with learned forward-only ($\lambda=0$) and
reverse-only ($\lambda=1$) variants. All scripts, split seeds, raw fold results,
and source-file hashes accompany the manuscript.

The 16 data sets span binary and multiclass tasks, low- and high-dimensional
representations, and moderate class imbalance. We report means over the ten
matched outer test folds, never pooling predictions across folds. Hyperparameter
selection and standardization are repeated independently inside every outer
training partition. This matched design ensures that each pairwise difference
uses identical train/test observations and that no test fold influences model
selection.

\section{Results}
The Friedman test rejects equal balanced-accuracy performance
($\chi^2_F=15.27$, $p=4.83\times10^{-4}$). Table~\ref{tab:overall} summarizes
dataset-level means. ML-ENN ranks first and improves balanced accuracy over
tuned KNN by 0.0132 on average, winning 14 of 16 datasets (Holm-adjusted
$p=0.0034$). Its balanced-accuracy difference from ENN is positive but not
significant (0.0012; adjusted $p=0.1403$). ML-ENN improves macro-F1 over KNN by
0.0110 ($p=0.0042$ adjusted) and over ENN by 0.0058 ($p=0.0155$ adjusted).

\begin{table}[t]
\caption{Mean performance over 16 datasets. Lower rank is better.}
\label{tab:overall}
\centering\small
\begin{tabular}{lrrrr}
\toprule
Method & Bal. acc. & Macro-F1 & Accuracy & Rank\\
\midrule
KNN & 0.8495 & 0.8515 & 0.8741 & 2.75\\
ENN & 0.8615 & 0.8568 & 0.8659 & 1.84\\
ML-ENN & \textbf{0.8627} & \textbf{0.8626} & \textbf{0.8827} & \textbf{1.41}\\
\bottomrule
\end{tabular}
\end{table}

\begin{table*}[t]
\caption{Balanced accuracy on every dataset, averaged over ten matched outer
folds. Bold identifies the best value in a row; ties are jointly bold.}
\label{tab:datasets}
\centering\footnotesize
\setlength{\tabcolsep}{7pt}
\begin{tabular}{lccc@{\hspace{1.2cm}}lccc}
\toprule
Dataset & KNN & ENN & ML-ENN & Dataset & KNN & ENN & ML-ENN\\
\midrule
Banknote & 0.9984 & \textbf{0.9987} & \textbf{0.9987} &
Mfeat factors & 0.9677 & 0.9665 & \textbf{0.9685}\\
Breast cancer & 0.9623 & 0.9634 & \textbf{0.9666} &
Phoneme & 0.8538 & \textbf{0.8775} & 0.8713\\
Diabetes & 0.7024 & \textbf{0.7142} & 0.6993 &
QSAR biodeg. & 0.8419 & 0.8460 & \textbf{0.8497}\\
Digits & 0.9752 & 0.9780 & \textbf{0.9780} &
Segment & 0.9522 & 0.9591 & \textbf{0.9636}\\
Glass & 0.6066 & 0.6300 & \textbf{0.6434} &
Sonar & 0.8427 & 0.8613 & \textbf{0.8693}\\
Haberman & 0.5754 & \textbf{0.6060} & 0.5620 &
Spambase & 0.9020 & 0.9123 & \textbf{0.9244}\\
Ionosphere & 0.7965 & 0.8349 & \textbf{0.8477} &
Vehicle & 0.7019 & 0.7178 & \textbf{0.7341}\\
Iris & 0.9433 & 0.9367 & \textbf{0.9500} &
Wine & 0.9694 & \textbf{0.9810} & 0.9762\\
\bottomrule
\end{tabular}
\end{table*}

\begin{figure}[t]
\centering
\includegraphics[width=\columnwidth]{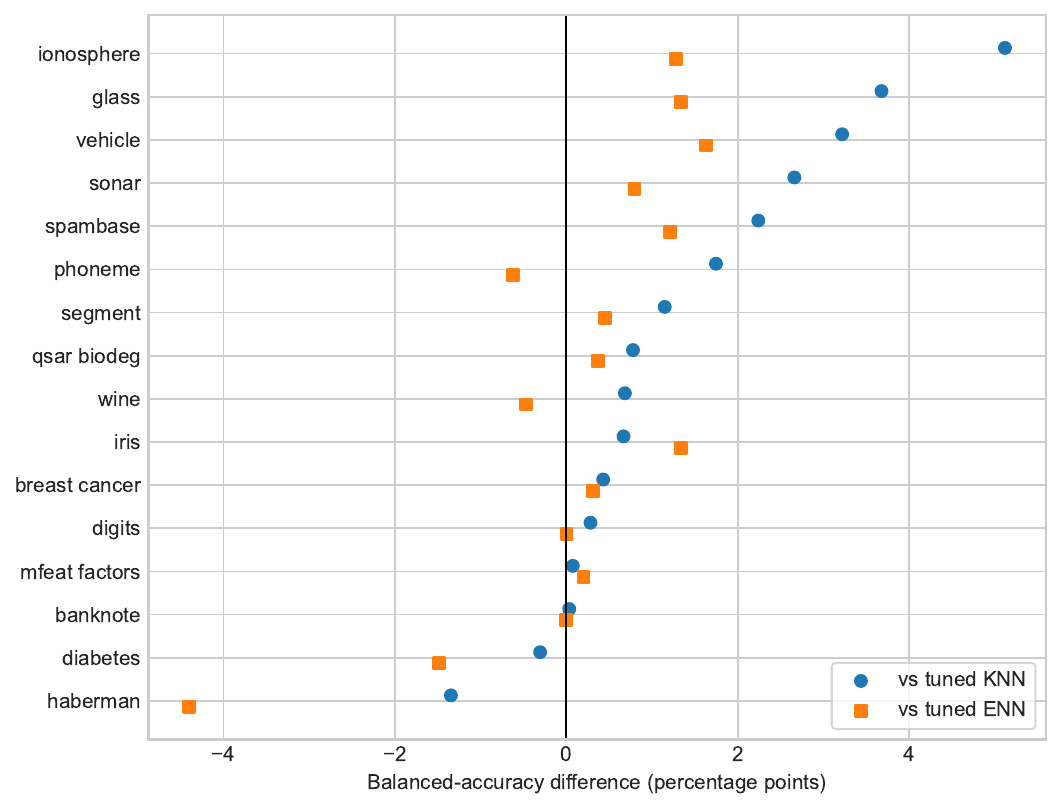}
\caption{Dataset-level balanced-accuracy differences. Positive values favor
ML-ENN.}
\label{fig:differences}
\end{figure}

Table~\ref{tab:datasets} shows that the aggregate advantage is broadly
distributed rather than caused by one outlier. Relative to KNN, ML-ENN is
higher on 14 datasets; the two losses, diabetes and Haberman, are also the
largest losses relative to ENN. Conversely, the largest gains occur on
Ionosphere, Sonar, Spambase, and Vehicle, where the reverse neighborhood can
add evidence not present in a fixed outgoing vote. ML-ENN is best or tied-best
on 11 of 16 datasets, while ENN is best or tied-best on six. These counts are
descriptive; the corrected dataset-level tests above provide the inferential
comparison.

\begin{figure}[t]
\centering
\includegraphics[width=\columnwidth]{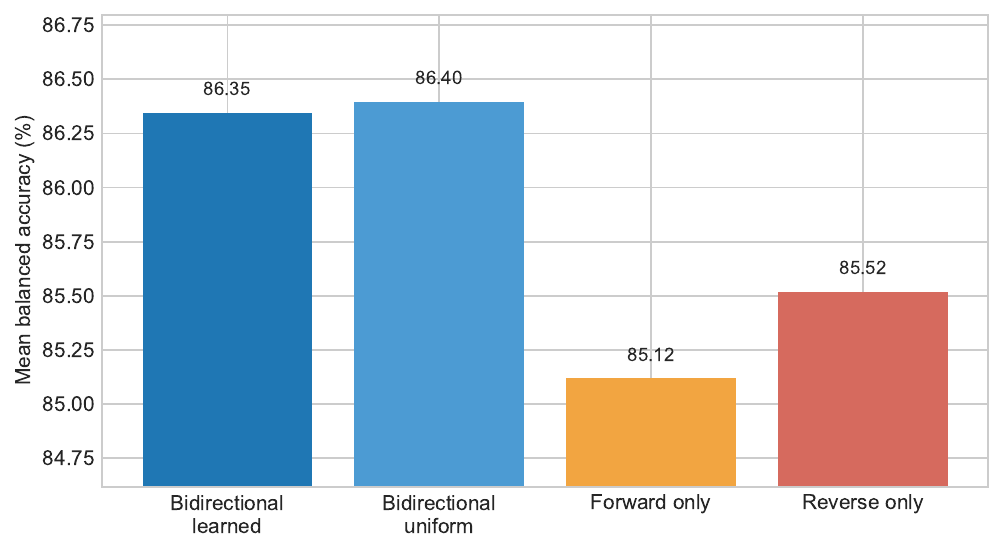}
\caption{Mean balanced accuracy in the component ablation.}
\label{fig:ablation}
\end{figure}

The directional ablation is decisive. Bidirectional ML-ENN exceeds
forward-only classification by 0.0123 balanced-accuracy points on average
(13/16 wins, $p=0.00061$) and reverse-only classification by 0.0083
(12/16 wins, $p=0.00658$). Uniform averaging slightly exceeds learned scale
weights in balanced accuracy (0.8640 versus 0.8635); the difference is not
significant. Figure~\ref{fig:ablation} supports the conclusion that the gain
comes from combining graph directions, not from weight fitting.

\begin{table}[t]
\caption{Matched dataset-level tests: ML-ENN minus each tuned baseline. $W/T/L$
denotes wins/ties/losses; $p_H$ is Holm-adjusted within metric.}
\label{tab:tests}
\centering\footnotesize
\begin{tabular}{llrrr}
\toprule
Metric & Baseline & Mean $\Delta$ & $W/T/L$ & $p_H$\\
\midrule
Bal. acc. & KNN & 0.0132 & 14/0/2 & 0.0034\\
          & ENN & 0.0012 & 11/1/4 & 0.1403\\
Macro-F1  & KNN & 0.0110 & 14/0/2 & 0.0042\\
          & ENN & 0.0058 & 12/1/3 & 0.0155\\
Accuracy  & KNN & 0.0086 & 14/0/2 & 0.0091\\
          & ENN & 0.0168 & 13/1/2 & 0.0026\\
\bottomrule
\end{tabular}
\end{table}

Controlled experiments provide complementary evidence. On deliberately mixed
local-scale geometry, ML-ENN reaches 0.9383 balanced accuracy versus 0.9348 for
KNN-7. On a noisy 30-dimensional problem it reaches 0.6391 versus 0.6188 for
KNN-15. Original ENN remains preferable on a synthetic imbalanced-overlap
problem, indicating that ML-ENN complements rather than dominates global
class-normalized coherence.

\subsection{Exploratory mechanism analysis}
\begin{figure}[t]
\centering
\includegraphics[width=\columnwidth]{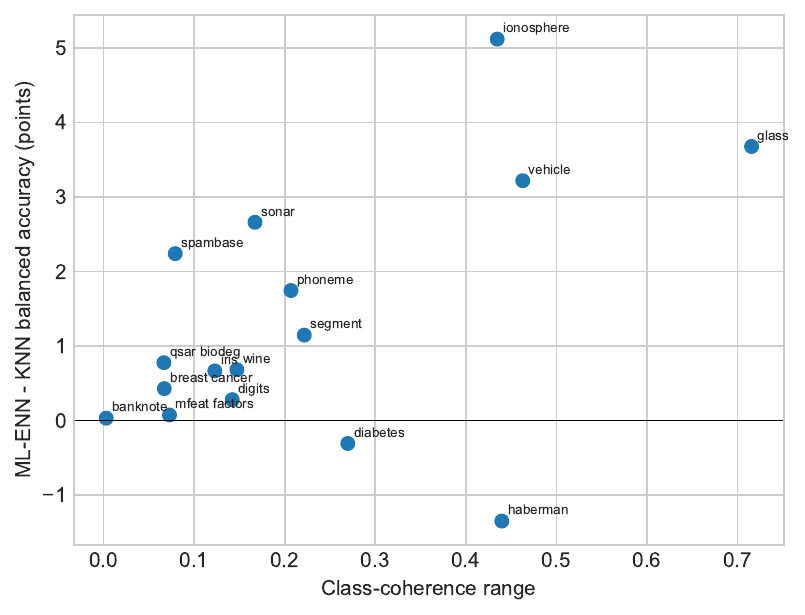}
\caption{Exploratory association between class-coherence heterogeneity and the
balanced-accuracy gain over KNN.}
\label{fig:mechanism}
\end{figure}

We additionally asked whether the improvement over KNN is associated with
training-graph heterogeneity. For descriptive analysis only, we computed at
$k=7$ the within-class coherence of each class and summarized each dataset by
the range and minimum of those class values. Across the 16 datasets, ML-ENN's
balanced-accuracy gain over KNN has Spearman correlation $\rho=0.788$ with the
coherence range ($p=2.86\times10^{-4}$) and $\rho=-0.862$ with minimum class
coherence ($p=1.78\times10^{-5}$). Figure~\ref{fig:mechanism} shows the former
relationship. The pattern is consistent with the design motivation: reverse
evidence and multiscale averaging are most useful when one outgoing
neighborhood scale represents classes unevenly.

This analysis is post hoc and uses the same 16 datasets as the performance
comparison; it therefore suggests a mechanism rather than proving one. In
particular, Haberman has substantial coherence heterogeneity yet is a failure
case, showing that the two summaries cannot determine performance alone. A
prospective study stratified by graph geometry would be needed to validate a
dataset-selection rule.

The runtime tradeoff follows the graph operations. Averaged fold timings are
not interpreted as a hardware-independent ranking because the reference
implementations emphasize traceability and use exact stable sorts. Nevertheless,
ML-ENN stores only training samples and per-scale radii after fitting, and one
query distance vector serves all three scales. Approximating nearest-neighbor indices could accelerate the forward search, but exact reverse admission also
requires a radius query. We left this approximation in our future work.



\section{Conclusions}
ML-ENN localizes the two candidate-dependent graph directions underlying ENN,
normalizes them by local density scale, and aggregates them across $k$. Its score is bounded, globally scale invariant, and stable in proportion to the edge mass incident to corrupted labels. Public-data ablations show that both directions are necessary, while learned scale weights add complexity without
reliable benefit.
ML-ENN provides a simple local extension of ENN. It significantly improves KNN and offers better macro-F1 than original ENN while avoiding per-dataset selection of a single neighborhood size.


\bibliographystyle{IEEEtranN}
\bibliography{references}

@article{cover1967nearest,
  author={Cover, Thomas and Hart, Peter},
  title={Nearest Neighbor Pattern Classification},
  journal={IEEE Transactions on Information Theory},
  volume={13}, number={1}, pages={21--27}, year={1967},
  doi={10.1109/TIT.1967.1053964}
}

@article{dudani1976distance,
  author={Dudani, Sahibsingh A.},
  title={The Distance-Weighted k-Nearest-Neighbor Rule},
  journal={IEEE Transactions on Systems, Man, and Cybernetics},
  volume={SMC-6}, number={4}, pages={325--327}, year={1976},
  doi={10.1109/TSMC.1976.5408784}
}

@article{tang2015enn,
  author={Tang, Bo and He, Haibo},
  title={{ENN}: Extended Nearest Neighbor Method for Pattern Recognition},
  journal={IEEE Computational Intelligence Magazine},
  volume={10}, number={3}, pages={52--60}, year={2015},
  doi={10.1109/MCI.2015.2437512}
}

@article{tang2017gir,
  author={Tang, Bo and He, Haibo},
  title={{GIR}-Based Ensemble Sampling Approaches for Imbalanced Learning},
  journal={Pattern Recognition}, volume={71}, pages={306--319}, year={2017},
  doi={10.1016/j.patcog.2017.06.019}
}

@article{pourseyyedi2019weighted,
  author={Pourseyyedi, Mona and Forghani, Yahya},
  title={Weighted Version of Extended Nearest Neighbors},
  journal={Neural Processing Letters}, volume={49}, number={1}, pages={227--237}, year={2019},
  doi={10.1007/s11063-018-9813-9}
}

@article{tang2020mcenn,
  author={Tang, Bo and He, Haibo and Zhang, Song},
  title={{MCENN}: A Variant of Extended Nearest Neighbor Method for Pattern Recognition},
  journal={Pattern Recognition Letters}, volume={133}, pages={116--122}, year={2020},
  doi={10.1016/j.patrec.2020.01.015}
}

@inproceedings{goldberger2005nca,
  author={Goldberger, Jacob and Hinton, Geoffrey E. and Roweis, Sam and Salakhutdinov, Ruslan},
  title={Neighbourhood Components Analysis},
  booktitle={Advances in Neural Information Processing Systems}, volume={17}, year={2005}
}

@article{weinberger2009lmnn,
  author={Weinberger, Kilian Q. and Saul, Lawrence K.},
  title={Distance Metric Learning for Large Margin Nearest Neighbor Classification},
  journal={Journal of Machine Learning Research}, volume={10}, pages={207--244}, year={2009}
}

@article{liu2023adaptive,
  author={Liu, Zicheng and Pan, Zhiwen and Dezert, Jean and Martin, Arnaud},
  title={Adaptive Evidential K-NN Classification: Integrating Neighborhood Search and Feature Weighting},
  journal={Information Sciences}, volume={648}, pages={119620}, year={2023},
  doi={10.1016/j.ins.2023.119620}
}

@article{demsar2006statistical,
  author={Dem\v{s}ar, Janez},
  title={Statistical Comparisons of Classifiers over Multiple Data Sets},
  journal={Journal of Machine Learning Research}, volume={7}, pages={1--30}, year={2006}
}

@article{vanschoren2014openml,
  author={Vanschoren, Joaquin and van Rijn, Jan N. and Bischl, Bernd and Torgo, Luis},
  title={{OpenML}: Networked Science in Machine Learning},
  journal={SIGKDD Explorations}, volume={15}, number={2}, pages={49--60}, year={2014},
  doi={10.1145/2641190.2641198}
}
\end{document}